\documentclass[letterpaper,10pt,conference]{ieeeconf}
\IEEEoverridecommandlockouts

\ifdefined\pagewidth
    \pagewidth=\paperwidth
    \pageheight=\paperheight
\fi

\usepackage{amssymb}
\usepackage{amsmath}
\usepackage{authblk}
\usepackage{bm}
\usepackage{booktabs}
\usepackage{comment}
\usepackage{graphicx}
\usepackage{hyperref}
\usepackage{listings}
\usepackage{makecell}
\usepackage{pdflscape}
\usepackage{siunitx}
\usepackage{tabularx}
\usepackage{threeparttable}

\graphicspath{{assets/}}

\providecommand{\bvec}[1]{\boldsymbol{#1}}

\title{
    Soft Aerial Grasping with GP-Corrected Constant-Curvature Whole-Body Planning
}

\author{
    Aabhash Bhandari$^{1}$,
    Jason Wakim Richards$^{1}$,
    Miguel Fernandez-Cortizas$^{1}$,
    and Holger Voos$^{1}$

    \thanks{$^{1}$All authors are with the Automation and Robotics Research Group, Interdisciplinary Centre for Security, Reliability, and Trust (SnT), University of Luxembourg, Luxembourg. 
    \{aabhash.bhandari, jason.richards, miguel.fernandez, holger.voos\}@uni.lu}

    \thanks{This research is funded in whole, or in part, by the Luxembourg National Research Fund (FNR), COSAMEX project, ref. 18887444.} 
}

\usepackage[acronym, nopostdot]{glossaries}

\newacronym{am}{AM}{Aerial Manipulation} 
\newacronym{dcm}{DCM}{Direction Cosine Matrix}
\newacronym{dof}{DOF}{degrees of freedom}
\newacronym{ee}{EE}{End Effector}
\newacronym{gp}{GP}{Gaussian Process}
\newacronym{nmpc}{NMPC}{Nonlinear Model Predictive Control}
\newacronym{mpc}{MPC}{Model Predictive Control}
\newacronym{pcc}{PCC}{Piecewise Constant Curvature}
\newacronym{rbsn}{RBSN}{Rigid-Body-Spring-Network}
\newacronym{rmse}{RMSE}{Root Mean Square Error}
\newacronym{rti}{RTI}{Real-Time Iteration}
\newacronym{sam}{SAM}{Soft Aerial Manipulation}
\newacronym{sitl}{SITL}{Software-In-The-Loop}
\newacronym{sra}{SRA}{Soft Robotic Arm}
\newacronym{uav}{UAV}{Unmanned Aerial Vehicle}
\newacronym{ik}{IK}{Inverse Kinematics}
\newacronym{il}{IL}{Imitation Learning}

\begin{document}

\maketitle 

% Each file owns its abstract environment or section heading. Keep the main
% file as an ordered list of inputs; add or reorder sections here as needed.
% ---------------------------------------------------------------------------- %
% @File:         00-abstract.tex
%
% @Brief:        Abstract and index terms
%
% @Date:         28/09/2026
% ---------------------------------------------------------------------------- %

\begin{abstract}
    Soft continuum arms offer inherent compliance, making them well suited for manipulation tasks where tolerance to positioning errors is essential. However, their integration with aerial platforms introduces significant control and planning challenges due to collision constraints, coupled UAV–arm motion, and inaccuracies in modelling soft arm deformation. This paper presents a hierarchical planning and control framework for a whole-body system comprising a soft continuum arm mounted on a fully actuated UAV, designed for grasping tasks. The proposed method combines constrained Inverse Kinematics (IK) for terminal configuration selection, RRT* for global collision-free path planning, and Nonlinear Model Predictive Control (NMPC) for real-time trajectory generation, complemented by a Gaussian Process (GP)-based correction to improve end-effector prediction accuracy. Extensive software-in-the-loop (SITL) experiments across two scenarios demonstrate the framework's ability to plan and execute grasping missions while satisfying system's physical and collision constraints. The GP correction reduced arm-model error by 60\% on a bench and approximately one-third during flight, improving the grasp success from 20\% to 80\% in the cluttered obstacle scenario.
\end{abstract}


% ---------------------------------------------------------------------------- %
% @File:         01-introduction.tex
%
% @Brief:        Motivation, prior work, and contributions
%
% @Date:         28/09/2026
% ---------------------------------------------------------------------------- %

\section{Introduction}
\label{sec:introduction}

Aerial manipulation enables an \acrfull{uav} to interact with its environment to perform tasks such as inspection, object grasping, and transportation. For grasping tasks, aerial manipulators typically combine a conventional multirotor with a gripper mounted on a rigid, multiple \acrfull{dof} arm \cite{ollero_past_present}. However, these systems face practical limitations: rigid arms increase system mass and complexity, while the underactuated platform constrains the achievable vehicle attitude, requiring the manipulator arm to orient the end-effector within the workspace. Fully actuated aerial platforms address the latter limitation by enabling independent control of translation and attitude, allowing the vehicle to exploit its orientation to reach manipulation configurations that would otherwise be inaccessible \cite{rashad_fully_act_review}. In parallel, rigid links are recently being replaced by soft continuum arms, which offer lighter weight, enhanced dexterity, and inherent compliance during physical interaction \cite{peng_aerial_continuum_manipulator}. Combining these developments leads to \acrfull{sam} systems that can change base orientation to extend their reachable task space while relying on a compliant arm to accommodate contact with the environment.

\begin{figure}
    \centering
    \includegraphics[width=0.95\linewidth]{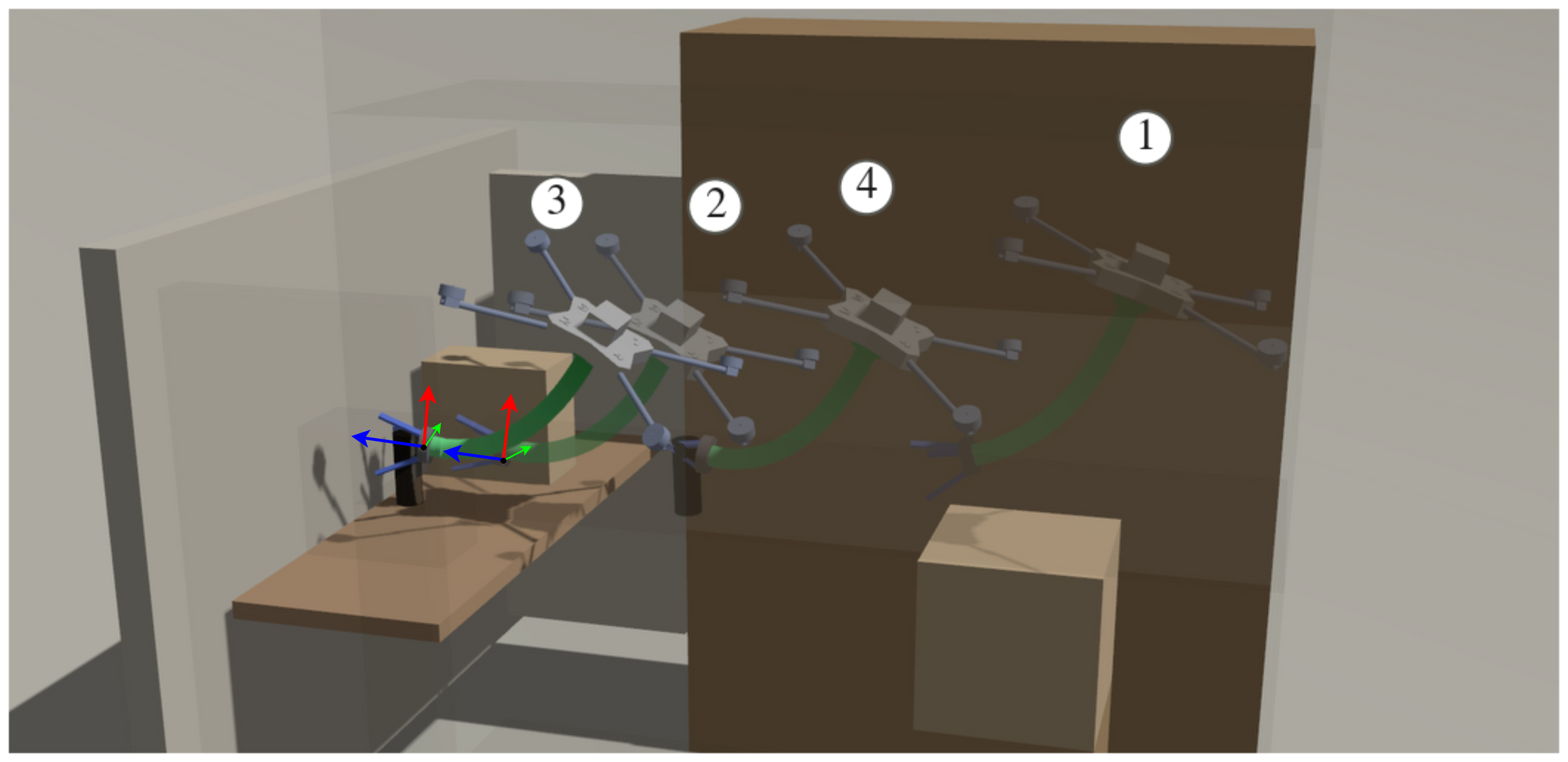}
    \caption{Overview of the proposed Soft Aerial Grasping system. A fully-actuated UAV carries a soft continuum arm with a gripper, to grasp a can in scenario A. Overlaid snapshots show the system in free-flight transit (1), at the selected approach configuration (2), at the terminal grasp configuration (3), and after grasping the object (4). The end-effector target frames define the approach and terminal grasp poses in the task space, illustrating the final approach of the gripper towards the grasp target.}
    \label{fig:overview}
\end{figure}

Motion planning for \acrshort{sam} systems in grasping tasks remains challenging, particularly in cluttered environments. The planner must first ensure a feasible terminal configuration for the whole system that satisfies the task requirements while avoiding collisions and respecting the system's physical limits \cite{lee_oam_control_planning}. For overactuated \acrshort{sam} systems, the redundancy can be exploited to select among multiple configurations that achieve the same end-effector pose, optimizing some criteria relevant to the task and environment. The planner must then find a whole-body trajectory that drives the system from an arbitrary initial state to the selected configuration through the environment while satisfying the relevant collision and dynamical constraints. Consequently, planning requires reasoning about the \acrshort{uav} and the soft arm as a whole, rather than treating the arm as an independent appendage \cite{cowlagi_hierarchical_planner_mpc}. This, in turn, calls for a simple system model that can be evaluated repeatedly during feasibility checks, trajectory sampling, and optimization.

Accurately modelling a soft continuum arm is difficult, as it can experience highly nonlinear deformations and complex interactions \cite{thuruthel_soft_manipulator_control}. High-fidelity models can capture these effects, but their computational cost makes them less suitable for planning methods that require frequent model evaluations. A common alternative is the kinematic \acrfull{pcc} model, in which a soft continuum arm is composed of finite constant-curvature arc sections \cite{webster_constant_curvature_review}. Such simplification is computationally cheap and is therefore attractive for planning. However, a real soft arm does not necessarily deform into a constant-curvature arc, particularly in aerial grasping tasks \cite{thuruthel_soft_manipulator_control}. Gravity-induced sag, payload forces at the end-effector, and interactions with the environment can all cause deviations from the predicted shape. As a result, a planner relying solely on the \acrshort{pcc} model may predict a grasp configuration that the physical arm cannot accurately reproduce, compromising end-effector placement and grasp reliability.

To address these challenges, we propose a hierarchical planning and model-correction framework for soft aerial grasping with a fully actuated \acrshort{uav} and a soft continuum arm. The framework separates grasp configuration selection from whole-body motion planning, allowing the planner to identify feasible approach and grasp configurations before computing a collision-free route. Both planning stages rely on a single constant-curvature arm model to keep model evaluations computationally efficient. To compensate for the discrepancies between this simplified model and the actual arm deformation, we introduce a \acrfull{gp}-based correction in the arm controller. Under quasi-static flight conditions, the correction pre-compensates the arm reference to improve end-effector placement without modifying the planning model. We validate the complete framework through \acrfull{sitl} experiments, considering two grasping scenarios in cluttered environments. The main contributions of this work are:

\begin{itemize}
    \item A hierarchical whole-body planner for a fully-actuated \acrshort{uav} equipped with a soft continuum arm for grasping tasks. This includes a prior selection of a feasible terminal whole-body configuration and a global-to-local whole-body planner to generate a collision-free trajectory.   
        
    \item A quasi-static \acrshort{gp}-based correction integrated into the arm controller to compensate for deviations from the constant-curvature prediction. 
    
\end{itemize}
% ---------------------------------------------------------------------------- %
% @File:         02-related-works.tex
%
% @Brief:        Links related works and other resaerch that has been done
%
% @Date:         05/10/26
% ---------------------------------------------------------------------------- %

\section{Related Works}
\label{sec:related-works}

Aerial manipulation with rigid arms has matured into a field with established modelling, control, and planning methods \cite{ollero_past_present}. Robust control and whole-body motion planning framework have been developed for an omnidirectional aerial manipulator for grasping tasks \cite{lee_oam_control_planning}. However, soft aerial manipulation has not yet reached the same level of integration. For grasping tasks, prior work has largely relied on passive complaint grippers or short soft appendages \cite{fishman_dynamic_grasping_drone}. While some methods achieve joint coordination of the gripper with the \acrshort{uav}, they focus on end-effector level compliance rather than a fully-articulated soft manipulator arm \cite{fishman_traj_opt_sam}. Joint modelling and control of a \acrshort{uav} with a soft continuum arm has also been developed \cite{szász_modeling_control_sam}. However, the work focuses on \acrfull{ee} tracking in task space without considering the obstacle and workspace constraints. Consequently, executing meaningful manipulation tasks in a cluttered environment requires a higher-level planner. While whole-body motion planning has been shown for a tendon-driven continuum arm on an underactuated \acrshort{uav}- where the arm alone has to orient the gripper \cite{peng_aerial_continuum_manipulator}- constrained tasks such as grasping require a planner that can realize a feasible whole-body configuration and generate a feasible motion trajectory toward it. 

Several aerial manipulation planners address both problems together. For example, whole-body planning has accounted for the tracking capabilities of the lower-level controller \cite{tognon_control_aware_planning}, and \acrfull{nmpc} has been used to generate whole-body trajectories directly \cite{lunni_nmpc_aerial_manipulation}. Similarly, in \cite{deng_wb_planning_am}, whole-body trajectory optimization is guided by \acrfull{il} to avoid poor local optima in challenging scenarios. In these approaches, the terminal configuration is either fixed in advance or left to a single trajectory optimization that runs up to the task-space target. For a redundant system, the first option discards alternative goal configurations, while the second makes the optimizer responsible for goal selection, obstacle avoidance, and dynamic feasibility at once.

Other works treat the two problems separately. Workspace goal regions represent pose constraints as regions rather than single goals, and goal configurations are sampled from them through constrained inverse kinematics \cite{berenson_workspace_goal_regions}. Goal configurations have also been selected for acquiring objects from a cluttered scene, as demonstrated on a dual-arm system \cite{zacharis_task_planning_gap}. Once a goal is chosen, hierarchical planners typically use a global graph- or sampling-based planner to find a collision-free route, and a local optimizer or \acrshort{nmpc} to refine it under dynamic constraints \cite{cowlagi_hierarchical_planner_mpc}. Even though this scheme has seen application in ground-based and rigid manipulator systems, to our knowledge, this separation has not been applied to a soft aerial manipulator with collision and system constraints. Both of its layers, however, depend on an arm model that is cheap enough to evaluate repeatedly.

Constant-curvature models are widely used in soft-arm planning due to their computational efficiency, but their simplifying assumptions can limit prediction accuracy when the arm exhibits non-constant curvature \cite{webster_constant_curvature_review}. Model-based approaches can address these discrepancies by estimating and compensating for kinematic errors online; for example, Kalman-filter-based methods update the \acrshort{pcc} Jacobian using measured end-effector motion \cite{continuum_kalman_jacobian_correction}. Learning-based approaches, such as \acrshort{gp} compensation has also been combined with conventional feedback control to improve soft-actuator tracking under nonlinearities and changing loads \cite{pawluchin_gp_compensation}. Similarly, learning-based methods have been also employed for improving the predictive accuracy, ranging from learned soft-robot kinematics \cite{thuruthel_soft_manipulator_control} to \acrshort{gp} residual models for \acrshort{mpc} \cite{hewing_cautious_gp_mpc}. However, existing approaches primarily target tracking with fixed-base arms or incorporate corrections directly into the planning model. For manipulators mounted on a fully-actuated floating base platform, vehicle's attitude and payload variations further influence arm deformation. To our knowledge, this dependence has not been addressed through a correction that improves arm control accuracy while leaving the planning model unchanged.

% ---------------------------------------------------------------------------- %
% @File:         03-problem-definition.tex
%
% @Brief:        Defines the problem which the paper is trying to tackle
%
% @Date:         05/10/26
% ---------------------------------------------------------------------------- %

\section{Problem Definition}
\label{sec:problem-definition}

\subsection{System Model}
\label{sec:system-model}

\begin{figure}[h]
    \centering
    \includegraphics[width=0.95\linewidth]{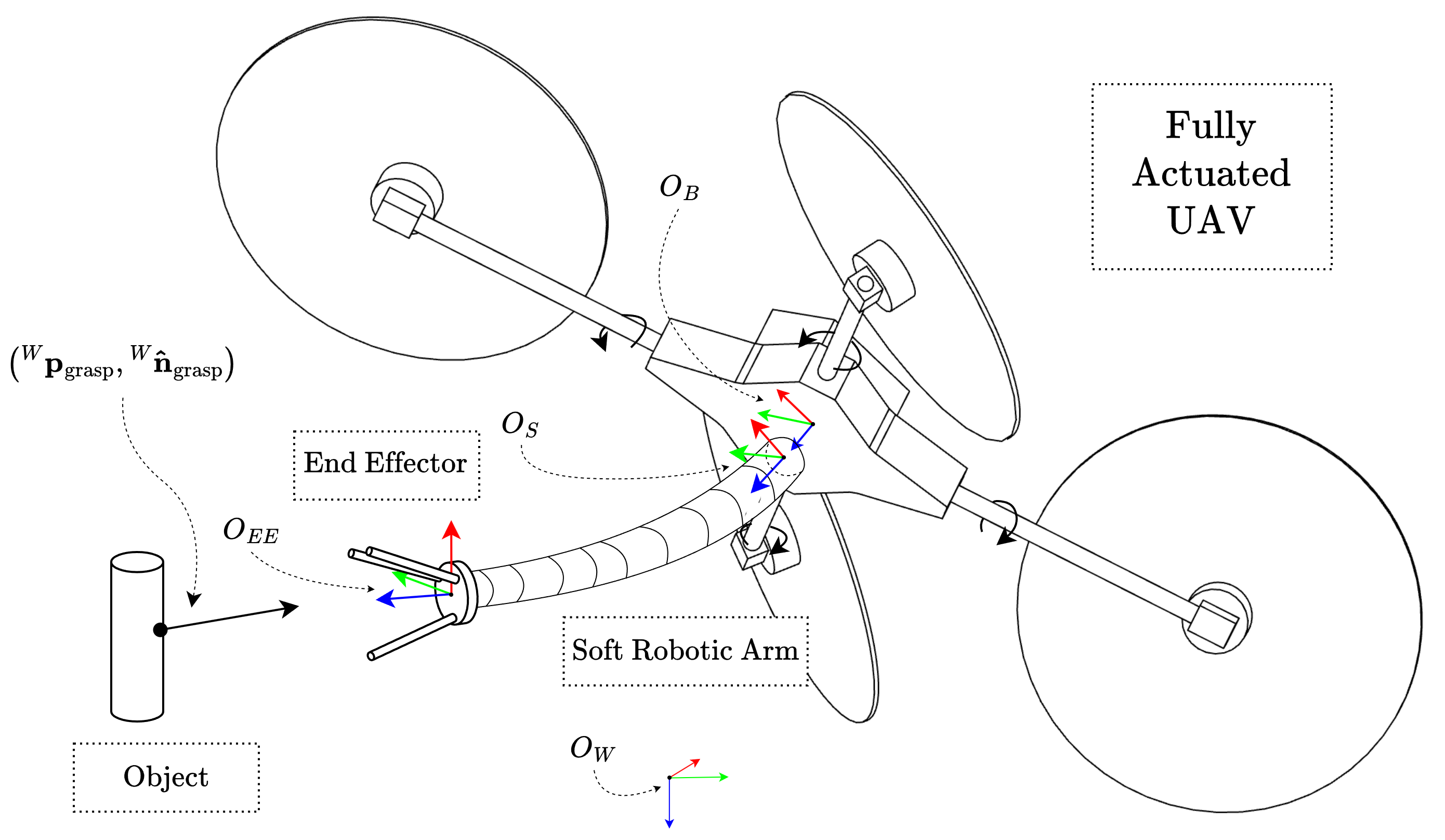}
    \caption{The fully-actuated \acrshort{sam}: a tilt-rotor \acrshort{uav} with a soft continuum arm and a three-finger gripper. Shown are the world frame $W$, body frame $B$, arm base frame $S$ and \acrlong{ee} frame $EE$, with origins $O_W$, $O_B$, $O_S$ and $O_{EE}$. The four independently tilting rotors allow the \acrshort{uav} to hold non-zero roll and pitch in hover. The arm is modelled as a single constant-curvature segment with bend angle $\theta$ and azimuth $\phi$. The 5-DOF grasp target $({}^{W}\bvec p_{\mathrm{grasp}}, {}^{W}\hat{\bvec n}_{\mathrm{grasp}})$ consists of the grasp-centre position and the approach axis, while the rotation about $\hat{\bvec n}_{\mathrm{grasp}}$ is left free.}
    \label{fig:fully-actuated-sam-system-diagram}
\end{figure}

The whole-body manipulator system is composed of a fully-actuated \acrshort{uav} with four independently tilting rotors and a tendon-driven soft continuum arm with a gripper at its tip, as shown in Fig. \ref{fig:fully-actuated-sam-system-diagram}. The \acrshort{uav} configuration and state are defined as $\bvec q_{\mathrm{uav}} = \left({}^{W}\bvec p,\ {}^{W}\bvec R_{B}\right)$ and $\bvec x_{\mathrm{uav}} = \left(\bvec q_{\mathrm{uav}},\ {}^{W}\bvec v,\ {}^{B}\bvec \omega\right)$, where ${}^{W}\bvec p$, ${}^{W}\bvec v$, ${}^W \bvec R_B \in SO(3)$ are the position, velocity, and orientation of the body-frame origin with respect to the world frame and ${}^{B}\bvec\omega$ is the body angular velocity. Euler angles representations for the \acrshort{uav}'s attitude are (${}^{W}\phi_B$, ${}^{W}\theta_B$, ${}^{W}\psi_B$).

The arm is modelled as a single inextensible constant-curvature segment of length $L$ without torsion. Its configuration is the bend angle $\theta$ and the azimuth of the bending plane $\phi$, $\bvec q_{\mathrm{arm}} = (\theta,\phi)$. Since $\phi$ is undefined at $\theta = 0$ and wraps at $\pm\pi$, the arm controller, the \acrshort{gp} and the planners work with the Cartesian bend coordinates $\bvec x_{\mathrm{arm}} = \left[\theta\cos\phi,\ \theta\sin\phi\right]^{\top}$  \cite{dellasantina_improved_state_parametrization}. The forward kinematics for the gripper end-effector $\mathrm{FK}_{\mathrm{EE}}(\bvec q)$ includes the EE position and approach axis given by  
\begin{equation}
    \begin{aligned}
        {}^{W}\bvec p_{\mathrm{EE}} &= {}^{W}\bvec p + {}^{W}\bvec R_{B}\left({}^{B}\bvec p_{S} + {}^{S}\bvec p_{\mathrm{tip}} + l_g\,{}^{S}\hat{\bvec t}\right), \\
        {}^{W}\hat{\bvec n}_{\mathrm{EE}} &= {}^{W}\bvec R_{B}\,{}^{S}\hat{\bvec t},
    \end{aligned}
    \label{eq:fk_ee}
\end{equation}
where, ${}^B \bvec p_S$ is the constant translation between the body and the base frame, ${}^S \bvec p_{tip}$ is the tip position, and ${}^S \hat {\bvec t}$ is the unit tangent at the tip. The grasp center lies a distance $l_g$ beyond the tip along ${}^S \hat {\bvec t}$.

% \begin{equation}
%     {}^{S}\bvec p_{\mathrm{tip}} = \frac{L}{\theta}
%     \begin{bmatrix} -(1-\cos\theta)\sin\phi \\ -(1-\cos\theta)\cos\phi \\ \sin\theta \end{bmatrix}, \quad
%     {}^{S}\hat{\bvec t} =
%     \begin{bmatrix} -\sin\theta\sin\phi \\ -\sin\theta\cos\phi \\ \cos\theta \end{bmatrix},
% \end{equation}

We treat the \acrshort{uav} and the arm as decoupled subsystems. The \acrshort{uav} controller is tuned for the fixed nominal mass of the whole system, with the added estimated mass of the grasped object. The varying inertia and external forces and moments are treated as disturbances. The arm controller tracks $\bvec x_{\mathrm{arm}}$ references in $S$ without using the \acrshort{uav} state, and sees the body attitude only through the gravity direction ${}^{S}\hat{\bvec g}$. The planners couple the two subsystems kinematically through (\ref{eq:fk_ee}), with the \acrshort{uav} reference expressed in $W$ and the arm reference in $S$.

\subsection{Problem Statement}
\label{sec:problem-statement}

The environment is a set $\mathcal O$ of static obstacles with known geometry. The object has a known pose, from which we derive a 5-DOF grasp target $\mathcal G = ({}^{W}\bvec p_{\mathrm{grasp}}, {}^{W}\hat{\bvec n}_{\mathrm{grasp}})$: the position of the grasp centre and the approach axis. The rotation about $\hat{\bvec n}_{\mathrm{grasp}}$ is left free. The approach \acrshort{ee} target ${}^{W}\bvec p_{a} = {}^{W}\bvec p_{\mathrm{grasp}} - d_a\,{}^{W}\hat{\bvec n}_{\mathrm{grasp}}$ lies a distance $d_a$ back along that axis, so the gripper reaches the object with a straight final motion.

Given $\mathcal O$, $\mathcal G$, $d_a$ and the current state, we seek
\begin{enumerate}
    \item a terminal pair $(\bvec q_a, \bvec q_f)$ with $\mathrm{FK}_{\mathrm{EE}}(\bvec q_a) = ({}^{W}\bvec p_{a}, {}^{W}\hat{\bvec n}_{\mathrm{grasp}})$ and $\mathrm{FK}_{\mathrm{EE}}(\bvec q_f) = ({}^{W}\bvec p_{\mathrm{grasp}}, {}^{W}\hat{\bvec n}_{\mathrm{grasp}})$,
    \item a whole-body trajectory $\bvec q(t)$, $t\in[0, T]$, from the current configuration through $\bvec q_a$ to $\bvec q_f$, on which the \acrshort{ee} moves along $\hat{\bvec n}_{\mathrm{grasp}}$ between $\bvec q_a$ and $\bvec q_f$, and
    \item references for the \acrshort{uav} and arm controllers that realise $\bvec q(t)$,
\end{enumerate}
such that, for all $t$,
\begin{equation}
    \begin{gathered}
        d\left(\bvec q(t), \mathcal O\right) \ge d_{\mathrm{hard}}, \hspace{0.5em}
        |{}^{W}\phi_B| \le \phi_{B,\max}, \hspace{0.5em}
        |{}^{W}\theta_B| \le \theta_{B,\max}, \\
        \theta \le \theta_{\max}, \hspace{0.5em}
        \|{}^{W}\bvec v\| \le v_{\max}, \hspace{0.5em}
        \|{}^{B}\bvec\omega\| \le \omega_{\max}, \hspace{0.5em}
        \|\dot{\bvec\kappa}\| \le \dot\kappa_{\max},
    \end{gathered}
    \label{eq:constraints}
\end{equation}
Here $d(\cdot, \mathcal O)$ is the smallest distance between the obstacles and a sphere model of the body, rotors, arm and gripper. A mission succeeds if the system reaches $\bvec q_f$ without collision, grasps the object, and holds it until the end of the mission.

% ---------------------------------------------------------------------------- %
% @File:         03-proposed-architecture.tex
%
% @Brief:        Describes the proposed architecture to solve the problem
%
% @Date:         05/10/2026
% ---------------------------------------------------------------------------- %

\section{Proposed Architecture}
\label{sec:proposed-architecture}

\begin{figure*}[t]
    \centering
    \includegraphics[width=\textwidth]{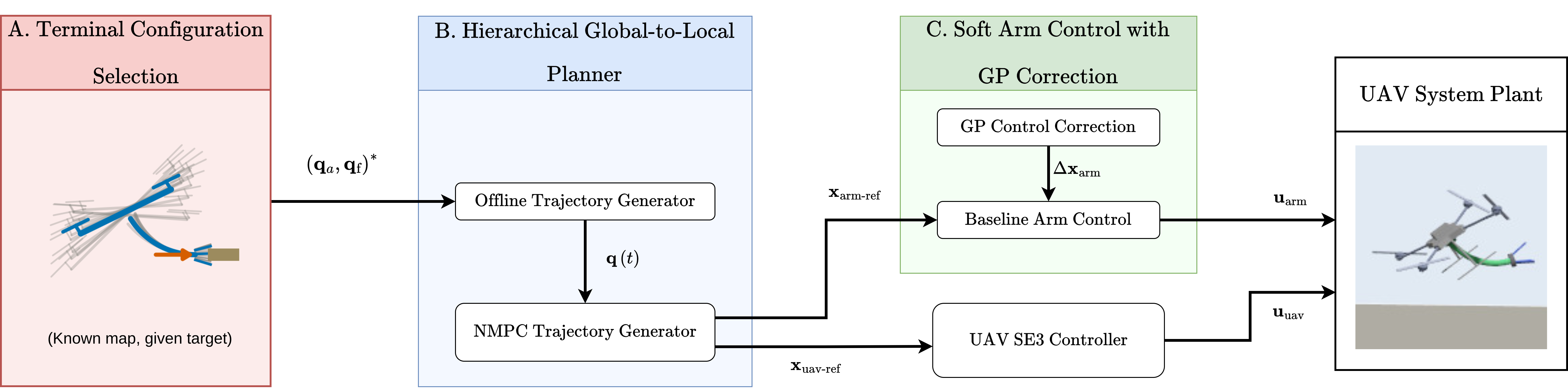}
    \caption{System architecture of the proposed planning and control framework. A) The approach and terminal configuration pair is selected by \acrshort{ik} sampling \acrshort{uav}'s attitude under whole-body constraints and ranking the feasible candidates for optimal grasping. B) The hierarchical global-to-local planner (RRT* and receding horizon \acrshort{nmpc}) generates a collision-free whole-body trajectory to reach the target configurations from an arbitrary initial configuration. C) The continuum arm controller applies a quasi-static \acrshort{gp} correction, conditioned on the arm's configuration, floating base orientation, and the tip payload, allowing the planner to use the cheap constant-curvature model for prediction. \text}
    \label{fig:system_architecture}
\end{figure*}

The overall architecture of the proposed hierarchical planning and control framework for soft aerial grasping is illustrated in Fig.~\ref{fig:system_architecture}, with the key contributions detailed in the following subsections.

\subsection{Stage-A: Terminal Configuration Selection}
\label{sec:terminal-configuration-selection}

\textit{Constrained IK sampling.} For a 5-DOF EE target, three of the eight whole-body \acrshort{dof} are redundant. We treat the \acrshort{uav} attitude as the redundant variable: we draw $N$ samples of the Euler angles $({}^{W}\psi_B, {}^{W}\phi_B, {}^{W}\theta_B)$ from a scrambled Sobol sequence and solve the remaining inverse kinematics in closed form. For a sampled attitude, the required approach axis in the arm base frame is ${}^{S}\hat{\bvec n} = {}^{W}\bvec R_{B}^{\top}\,{}^{W}\hat{\bvec n}_{\mathrm{grasp}}$. Since the tip tangent of the arc must equal this axis, the bend is unique:
\begin{equation}
    \theta = \arccos\left({}^{S}\hat n_{z}\right), \qquad
    \phi = \operatorname{atan2}\left(-{}^{S}\hat n_{x},\, -{}^{S}\hat n_{y}\right).
\end{equation}
Because (\ref{eq:fk_ee}) is affine in ${}^{W}\bvec p$, the \acrshort{uav} position then follows directly as
\begin{equation}
    {}^{W}\bvec p = {}^{W}\bvec p_{\mathrm{grasp}} - {}^{W}\bvec p_{\mathrm{EE}}\left(\bvec 0, {}^{W}\bvec R_{B}, \bvec q_{\mathrm{arm}}\right),
\end{equation}
where the second term is the \acrshort{ee} position for a \acrshort{uav} at the origin. The IK is exact, and its only failure mode is $\theta > \theta_{\max}$. Every sample therefore lies on the task manifold and satisfies the attitude and bend limits by construction; a sample is rejected only if its clearance is below $d_{\mathrm{hard}}$. Yaw covers the free rotation about the approach axis. The same procedure applied to the approach target ${}^{W}\bvec p_a$ gives a set of approach configurations.

\textit{Pairing and segment validation.} Each feasible grasp configuration $\bvec q_f$ defines a natural approach configuration $\bvec q_a$ with the same attitude and bend and the \acrshort{uav} shifted by $-d_a\,{}^{W}\hat{\bvec n}_{\mathrm{grasp}}$, so that the final approach is a pure translation. We also form gated pairs that combine sampled approach and grasp configurations whose attitude, bend and \acrshort{uav} position differ by less than set thresholds, which lets the vehicle reorient slightly during the final approach. Instead of assuming that feasible end points imply a feasible segment, we check the attitude limits and the clearance at interpolated configurations along each pair.

\textit{Ranking.} Valid pairs $\mathcal C=(\bvec q_a,\bvec q_f)$ are ranked by
\begin{equation}
    J_{\mathrm{pair}} = w_c J_c + w_d J_d + w_h J_h + w_a J_a + w_n J_n.
    \label{eq:jpair}
\end{equation}
The clearance term $J_c=\sum_{i} b(d_i)$ applies the barrier $b(d) = \operatorname{clip}_{[0,1]}\big((d_{\mathrm{safe}}-d)/(d_{\mathrm{safe}}-d_{\mathrm{hard}})\big)^2$ to the worst clearance $d_i$ of each body part (body, rotors, arm and gripper) along the segment, so that a single close part is penalised. The dexterity term $J_d$ penalises low manipulability along the segment, using the Yoshikawa measure \cite{yoshikawa1985} $\sqrt{\det(\bvec J^{\top}\bvec J)}$ with $\bvec J=\partial\,{}^{W}\bvec p_{\mathrm{EE}}/\partial\bvec\kappa$, normalised by its straight-arm value, together with the proximity to $\theta=0$ and $\theta_{\max}$. The hover term $J_h = \tfrac12\sum_{\bvec q\in\mathcal C}\big[({}^{W}\phi_B/\phi_{B,\max})^2+({}^{W}\theta_B/\theta_{B,\max})^2\big]$ uses roll and pitch as a proxy for hover effort, with yaw left free. The approach term $J_a$ penalises attitude and bend changes between $\bvec q_a$ and $\bvec q_f$, and $J_n$ weakly favours level flight and a straight arm.

\textit{Selection.} The lowest-cost pair is selected together with a few backups, each differing from all previously selected pairs by a minimum angle in arm azimuth or yaw.

\subsection{Stage-B: Global RRT$^\star$ Planner and Receding-Horizon \acrshort{nmpc}}
\label{sec:global-rrt-star-planner}

\textit{Global planner.} A path from the current configuration to $\bvec q_a$ is planned once with RRT$^\star$ \cite{karaman_sampling_optimal_planning} in the 8-D configuration space, using the metric
\begin{equation}
    \rho(\bvec q_1,\bvec q_2) = \lVert\Delta{}^{W}\bvec p\rVert + \angle({}^{W}\bvec R_{B,1},{}^{W}\bvec R_{B,2}) + \lVert\Delta\bvec\kappa\rVert,
\end{equation}
where $\angle(\cdot,\cdot)$ is the geodesic rotation angle. Positions are sampled in a box enclosing the start, the goal and the obstacles, with goal biasing. Before sampling, the planner tries to connect start and goal directly, and it stops by an anytime rule: when the cost is close to a straight-line lower bound, when the cost stops improving, or at a time cap. Steering is linear in ${}^{W}\bvec p$ and $\bvec\kappa$ and spherical-linear in ${}^{W}\bvec R_{B}$. A state is valid if it satisfies (\ref{eq:constraints}), and edges are checked densely enough that no collision sphere moves more than a set distance between checks. The path is then shortened by random shortcutting and waypoint pruning, and its corners are replaced by quadratic B\'ezier blends that are validated again.

The geometric path $\bvec q(s)$ is then time-parametrised by a forward--backward integration in arc length $s$, with the speed bounded by the linear-velocity, body-angular-velocity, and curvature-rate limits. The mission profile is kept deliberately slow to maintain quasi-static conditions for the soft arm, avoiding complex dynamic effects that are difficult to model and compensate for. The timed trajectory $\bvec q(t)$ starts at rest and comes to rest at $\bvec q_a$. The final approach $\bvec q_a\to\bvec q_f$ is a straight segment with its own, lower speed limit. Because interpolation can violate limits that hold at the waypoints, the executed trajectory is validated densely against the hard limits, including a bound on the \acrshort{ee} deviation from the approach axis during the final approach.

\textit{Local planner.} The \acrshort{nmpc} refines the global trajectory with a low-order kinematic model of both subsystems, with the assumption that each is stabilised by its own controller. Its state and input are
\begin{equation}
    \bvec x_{\mathrm{nmpc}} = \left({}^{W}\bvec p, {}^{W}\bvec v, {}^{W}\bvec R_{B}, \bvec\kappa, \dot{\bvec\kappa}\right), \quad
    \bvec u_{\mathrm{nmpc}} = \left({}^{W}\bvec a, {}^{B}\bvec\omega, \ddot{\bvec\kappa}\right)
\end{equation}
with ${}^{W}\dot{\bvec p} = {}^{W}\bvec v$, ${}^{W}\dot{\bvec v} = {}^{W}\bvec a$, ${}^{W}\dot{\bvec R}_B = {}^{W}\bvec R_B [{}^{B}\bvec \omega]_\times$ and a double integrator in $\bvec\kappa$, discretised with RK4. The \acrshort{ee} pose in the cost is computed from the predicted state through (\ref{eq:fk_ee}). At each step, the \acrshort{nmpc} solves
\begin{equation}
    \begin{aligned}
        & \min_{\bvec x_{\mathrm{nmpc}},\bvec u_{\mathrm{nmpc}}}\; \sum_{k=0}^{N-1}\ell_k(\bvec x_k,\bvec u_k) + \ell_N(\bvec x_N) \\
        & \text{s.t.}\quad \bvec x_{k+1}=\bvec F(\bvec x_k,\bvec u_k),\; \bvec x_0=\hat{\bvec x}_{\mathrm{nmpc}},
    \end{aligned}
\end{equation}
over a horizon of $N$ steps of length $\Delta t$, with the stage cost
\begin{equation}
    \begin{aligned}
        \ell_k ={}& \lVert\bvec x_k-\bvec x_k^{r}\rVert_{\bvec Q}^2 + \lVert\bvec u_k\rVert_{\bvec R}^2 + w_{\parallel}(\alpha)\, e_{\parallel}^2 + w_{\perp}(\alpha)\lVert\bvec e_{\perp}\rVert^2 \\
        &+ w_d(\alpha)\,J_{\mathrm{dex}}(\bvec\kappa_k) + (1-\alpha)\,w_n\lVert\bvec\kappa_k\rVert^2,
    \end{aligned}
\end{equation}
where $\bvec x^r$ is the time-parametrised global trajectory, $e_\parallel$ and $\bvec e_\perp$ are the \acrshort{ee} position errors along and across ${}^{W}\hat{\bvec n}_{\mathrm{grasp}}$, and $J_{\mathrm{dex}}$ is the normalised manipulability penalty of Stage-A. The phase variable $\alpha\in[0,1]$ is a cubic smooth step of the \acrshort{ee}-to-target distance. As the gripper nears the object, the \acrshort{ee} and dexterity weights grow gradually. Far from the target the \acrshort{nmpc} thus tracks the whole-body route; close to it, the priority shifts to aligning the gripper with the approach axis. A soft terminal \acrshort{ee} cost is active near the end of the approach. Speed, curvature, curvature rate, roll and pitch are soft-constrained slightly inside their limits, and inputs and altitude are hard-bounded.

The problem is solved with the \acrfull{rti} scheme \cite{diehl_real_time_iteration} in acados \cite{verschueren_acados_optimal_control}: one Gauss--Newton SQP iteration per control cycle, with the QP solved by HPIPM. The previous solution, shifted by the elapsed time and completed from the global trajectory, is used as warm-start for the next solve; a solution that fails the convergence check is discarded, and the previous valid horizon is used instead.

\subsection{Stage-C: Soft-Arm Control with \acrshort{gp} Correction}
\label{sec:soft-arm-control-with-gp-correction}

\textit{Nominal controller.} The closed-loop soft arm controller tracks the reference $\bvec x_{\mathrm{arm}}^{\mathrm{cmd}}$ using the estimated arm state $\hat{\bvec x}_{\mathrm{arm}}$ obtained from the measured tip position. With the tracking error $\bvec e = \bvec x_{\mathrm{arm}}^{\mathrm{cmd}} - \hat{\bvec x}_{\mathrm{arm}}$, the controller computes
\begin{equation}
    \bvec x_{\mathrm{c}} = k_c \left( \bvec x_{\mathrm{arm}}^{\mathrm{cmd}} + k_p\, \bvec e + k_i \!\int \bvec e\,\mathrm{d}t \right),
\end{equation}
where $k_c$ is a feed-forward curvature scale. The command is allocated to the tendon lengths through the constant-curvature map
\begin{equation}
    \bvec l = l_0\bvec 1 - r\left(\bvec J\bvec x_{\mathrm{c}} - \min_i\,[\bvec J\bvec x_{\mathrm{c}}]_i\,\bvec 1\right), \qquad
    \bvec J = \begin{bmatrix}
        1 & 0 \\
        -\frac{1}{2} & \frac{\sqrt{3}}{2} \\
        -\frac{1}{2} & -\frac{\sqrt{3}}{2}
    \end{bmatrix},
\end{equation}
with rest length $l_0$ and tendon pitch radius $r$. Since tendons can only pull, the commands are shifted so that the least-loaded tendon stays at its rest length. The only remaining limit is the minimum length $l_{\min}$, at which a tendon reaches its maximum tension. While a command is clamped there, a conditional anti-windup scheme keeps an integrator update only if it moves the command back inside the limit.

\textit{Configuration-dependent error.} For the slow mission profiles considered in this work, the arm-model error is assumed to be quasi-static. The major relevant factors affecting the steady-state EE tracking error, under quasi-static conditions, were identified to be payload mass, floating base orientation, and arm's curvature. Without correction, on a bench grid of closed-loop steady states, the median \acrshort{ee} error grows from $12.6$ to $24.3$~mm as the object mass increases from $0$ to $216$~g, from $8.1$ to $26.5$~mm as the base tilt increases from $0^\circ$ to $54^\circ$, and from $14.4$ to $24.0$~mm as the bend increases from $10^\circ$ to $80^\circ$. These systematic error are predictable and can be compensated in the controller. We learn the residual 
\begin{equation}
    \Delta\bvec x_{\mathrm{arm}} = \bvec g(\bvec z), \quad
    \bvec z = \left(\bvec x_{\mathrm{arm}}, {}^{S}\hat{\bvec g}, m_{\mathrm{tip}}\right), \quad
    {}^{S}\hat{\bvec g} = {}^{W}\bvec R_{B}^{\top}\bvec e_3,
\end{equation}
where $\Delta\bvec x_{\mathrm{arm}} = \bvec x_{\mathrm{arm}}^{\mathrm{fit}} - \bvec x_{\mathrm{arm}}^{\mathrm{cmd}}$ is the difference between the constant-curvature state that best fits the measured \acrshort{ee} pose, in a least-squares sense, and the commanded one, ${}^{S}\hat{\bvec g}$ is the gravity direction in the arm base frame and $m_{\mathrm{tip}}$ is the total tip mass. Expressing gravity in $S$ makes the model invariant to yaw.

\textit{Data and model.} The training data is collected under the nominal controller, over Sobol-sampled arm curvature, base orientations emulated by rotating gravity in the base frame, and tip masses (Sec.~\ref{sec:experimental-evaluation}). Each output of $\bvec g$ is modelled by an independent exact \acrshort{gp} \cite{rasmussen_gaussian_processes_ml} with an ARD Mat\'ern-5/2 kernel plus white noise, over a linear parametric mean in $[\bvec x_{\mathrm{arm}},\, m_{\mathrm{tip}}{}^{S}\hat{\bvec g},\, m_{\mathrm{tip}},\, 1]$, with hyperparameters fitted by maximising the marginal likelihood.

\textit{Integration.} At each control step, the posterior mean $\bvec\mu(\cdot)$ pre-compensates the reference before the nominal controller,
\begin{equation}
    \bvec x_{\mathrm{arm}}^{\mathrm{cmd}} = \bvec x_{\mathrm{arm}}^{\mathrm{ref}} - \mathcal B\big(\bvec\mu(\bvec z^{\mathrm{ref}})\big),
\end{equation}
where $\mathcal B$ applies a rate limit and smooth blending. The correction is blended out when the query leaves the training envelope in bend, tilt or tip mass, when the predicted correction exceeds a trust region, when the nearest training samples are mostly saturated or unsettled, or when the corrected command would saturate a tendon.  
% ---------------------------------------------------------------------------- %
% @File:         05-experimental-evaluation.tex
%
% @Brief:        Experimental setup, results, and discussion
%
% @Date:         28/09/2026
% ---------------------------------------------------------------------------- %

\section{Experimental Evaluation}
\label{sec:experimental-evaluation}

\subsection{Simulation and Experimental Setup}

The proposed method was evaluated in \acrfull{sitl} simulations built over a custom PX4 stack and Gazebo; no hardware experiments are reported. Following \cite{marcellini_icuas_px4}, the PX4 framework was modified to include the Gazebo model of the fully actuated platform and control allocation for its tilting-rotor geometry. A geometric nonlinear controller, operating directly on SE(3), was designed to track translational and rotational references, at $20$~Hz, for the aerial platform. The soft arm is simulated in Gazebo as a \acrfull{rbsn}. Its $0.50$~m hollow tendon-driven backbone ($25/20$~mm outer/inner diameter) comprises $30$ rigid segments connected by elastic joints with bending stiffness $EI = 0.349$~N\,m$^2$ and viscous damping. A plugin applies pull-only tendon forces, limited to $180$~N. A $120$~g three-finger gripper is mounted at the tip, with its grasp centre $7.2$~cm beyond the tip. The \acrshort{rbsn} simulates the full multibody dynamics, including gravity sag, tip payload, base motion, and tendon saturation. Thus, the mismatch with the planner's \acrshort{pcc} model arises from the simulated physics rather than being introduced synthetically.

Two scenarios are considered for the evaluation. In Scenario~A, a $150$~g can is placed in a table cusp enclosed by walls and a roof, reached through a tunnel formed by box stacks; during the final approach, both the \acrshort{uav} and arm are constrained by the surroundings. In Scenario~B, a $150$~g can is mounted coaxially in a wall socket, and the \acrshort{uav} follows a route of approximately $14$~m through a room containing slalom obstacles. Each scenario was flown five times without the \acrshort{gp} correction as baseline and five times with the correction, for a total of $20$ end-to-end \acrshort{sitl} missions. In simulation, a grasp counts as successful when the gripper attaches the object: while the gripper is closed, the object origin must lie within an attach radius $r_{\mathrm{att}}$ of the grasp centre and at least one finger must touch the object. The simulations were performed on a laptop CPU equipped with Intel Core i9-11950H, 8~cores, 32~GB RAM. The parameters used in every run are listed in Table~\ref{tab:parameters}.

\begin{table}[h]
\centering
\caption{Parameters used in all runs.}
\label{tab:parameters}
\footnotesize
\setlength{\tabcolsep}{3pt}
\begin{tabular}{@{}>{\raggedright\arraybackslash}p{0.32\linewidth}>{\raggedright\arraybackslash}p{0.32\linewidth}>{\raggedright\arraybackslash}p{0.32\linewidth}@{}}
\toprule
Parameter & Symbol & Value \\
\midrule
\multicolumn{3}{@{}l}{\textit{Stage-A}} \\
IK samples & $N_s$ & 2048 \\
Roll, pitch limits & $\phi_{B,\max}$, $\theta_{B,\max}$ & $35^\circ$, $35^\circ$ \\
Curvature limit & $\theta_{\max}$ & $70^\circ$ \\
Hard, safe clearance & $d_{\mathrm{hard}}$, $d_{\mathrm{safe}}$ & 5~cm, 25~cm \\
Approach distance & $d_a$ & 0.20~m \\
Ranking weights & $(w_c, w_d, w_h, w_a, w_n)$ & (100, 10, 3, 1, 0.3) \\
\midrule
\multicolumn{3}{@{}l}{\textit{Stage-B}} \\
Max.\ speed, acceleration & $v_{\max}$, $a_{\max}$ & 0.6~m/s, 0.8~m/s$^2$ \\
Max.\ angular rate, curvature rate & $\omega_{\max}$, $\dot\kappa_{\max}$ & 0.4~rad/s, 0.75~m$^{-1}$s$^{-1}$ \\
\acrshort{nmpc} horizon, step, rate & $N$, $\Delta t$ & 20, 0.1~s, 20~Hz \\
Phase ramp & $\alpha$ & 2.0 $\to$ 0.5~m \\
\acrshort{ee} and dexterity weights, far $\to$ near & $w_\parallel$, $w_\perp$, $w_d$ & 2$\to$20, 10$\to$100, 4$\to$40 \\
\midrule
\multicolumn{3}{@{}l}{\textit{Stage-C}} \\
Arm controller gains & $k_c$, $k_p$, $k_i$ & 0.25, 0.4, 0.7~s$^{-1}$ \\
Training samples & -- & 2054 \\
Training envelope: curvature, attitude & -- & $\le 84^\circ$, $\le 54^\circ$ \\
Training envelope: tip mass & $m_{\mathrm{tip}}$ & 0.120--0.336~kg \\
\bottomrule
\end{tabular}
\end{table}

% ---------------------------------------------------------------------------- %
% TERMINAL CONFIGURATION SELECTION (STAGE-A)
% ---------------------------------------------------------------------------- %

\subsection{Terminal Configuration Selection in Clutter}

\begin{figure}[h]
    \centering
    \includegraphics[width=0.925\linewidth]{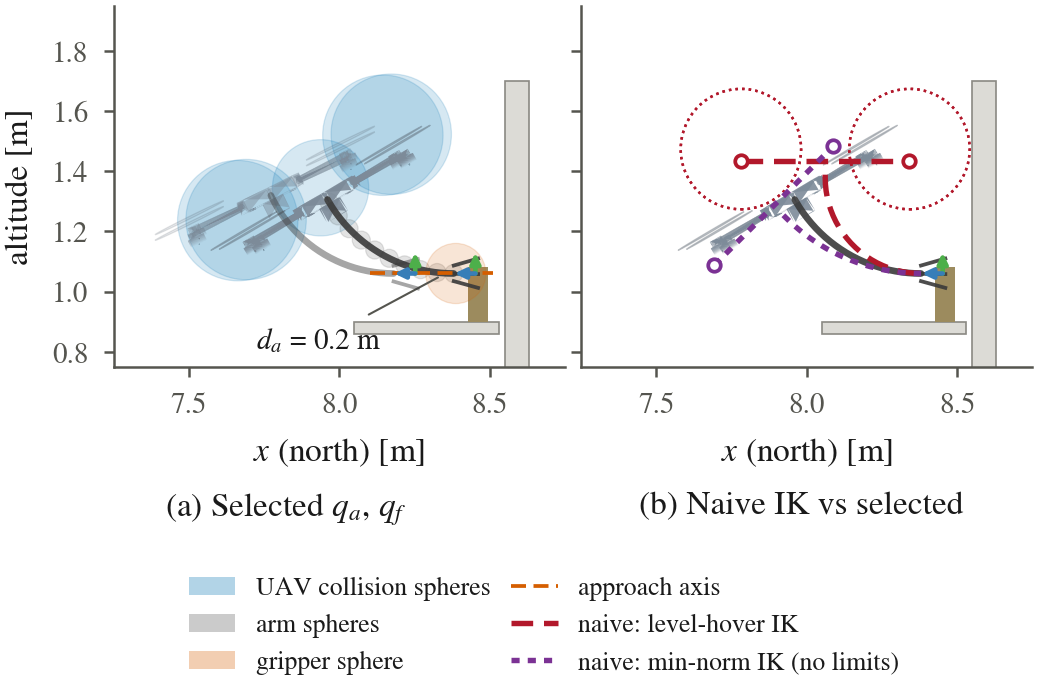}
    \caption{Terminal configuration selection in Scenario A. a) The selected, lowest-cost configuration pair with the \acrshort{ee} targets and the whole-body collision model. b) A level-hover and an unconstrained minimum-norm IK solution for the same target, overlaid on the selected configuration. Both violate the constraints.}
    \label{fig:terminal_selection}
\end{figure}

\subsubsection{Reorientation and Feasibility Constraints}
In both scenarios, the horizontal approach axis requires $90^\circ$ of reorientation from the straight-arm configuration, shared between the UAV and arm. Naive IK solutions are unable to satisfy the system limits: level hover requires $90^\circ$ of arm curvature, exceeding the limit by $20^\circ$, while unconstrained minimum-norm IK requires $45^\circ$ of roll, exceeding the attitude limit by $10^\circ$ (Fig.~\ref{fig:terminal_selection}b). Feasible solutions therefore occupy a narrow range of approximately $20$--$35^\circ$ roll and $55$--$70^\circ$ arm bend. The curvature limit alone rejects 79\% of the 2048 samples. In Scenario A, collision constraints reject a further 14.4\% of samples. The rotor sphere is the closest body part in every rejected case (Fig.~\ref{fig:terminal_selection}a). In less cluttered Scenario B, collision checking rejects none of the remaining grasp samples.

\subsubsection{Ranking and Final-Approach Reorientation}
A constrained minimum-norm IK solution can also produce a feasible configuration. However, ranking multiple feasible candidates makes it possible to prioritise clearance, hover optimality, and dexterity according to the task (Table~\ref{tab:parameters}), depending on the task and environment. In Scenario A, the selected grasp configuration has a $10.4^\circ$ margin to the bend limit and $12.0\,\mathrm{cm}$ of rotor-sphere clearance. Further, the gated terminal configuration pair allows the system to reorient itself to avoid the obstacles while the gripper approaches the target along the predefined approach axis. In scenario-A, the \acrshort{uav} rolls from $26.3^\circ$ to $30.4^\circ$ while the arm bend decreases from $63.7^\circ$ to $59.6^\circ$ during the grasping approach. In open Scenario B, the selected natural pair requires only translation.

% ---------------------------------------------------------------------------- %
% WHOLE-BODY MOTION (STAGE-B)
% ---------------------------------------------------------------------------- %

\subsection{Whole-Body Motion Execution}

\begin{figure}[h]
    \centering
    \includegraphics[width=0.925\linewidth]{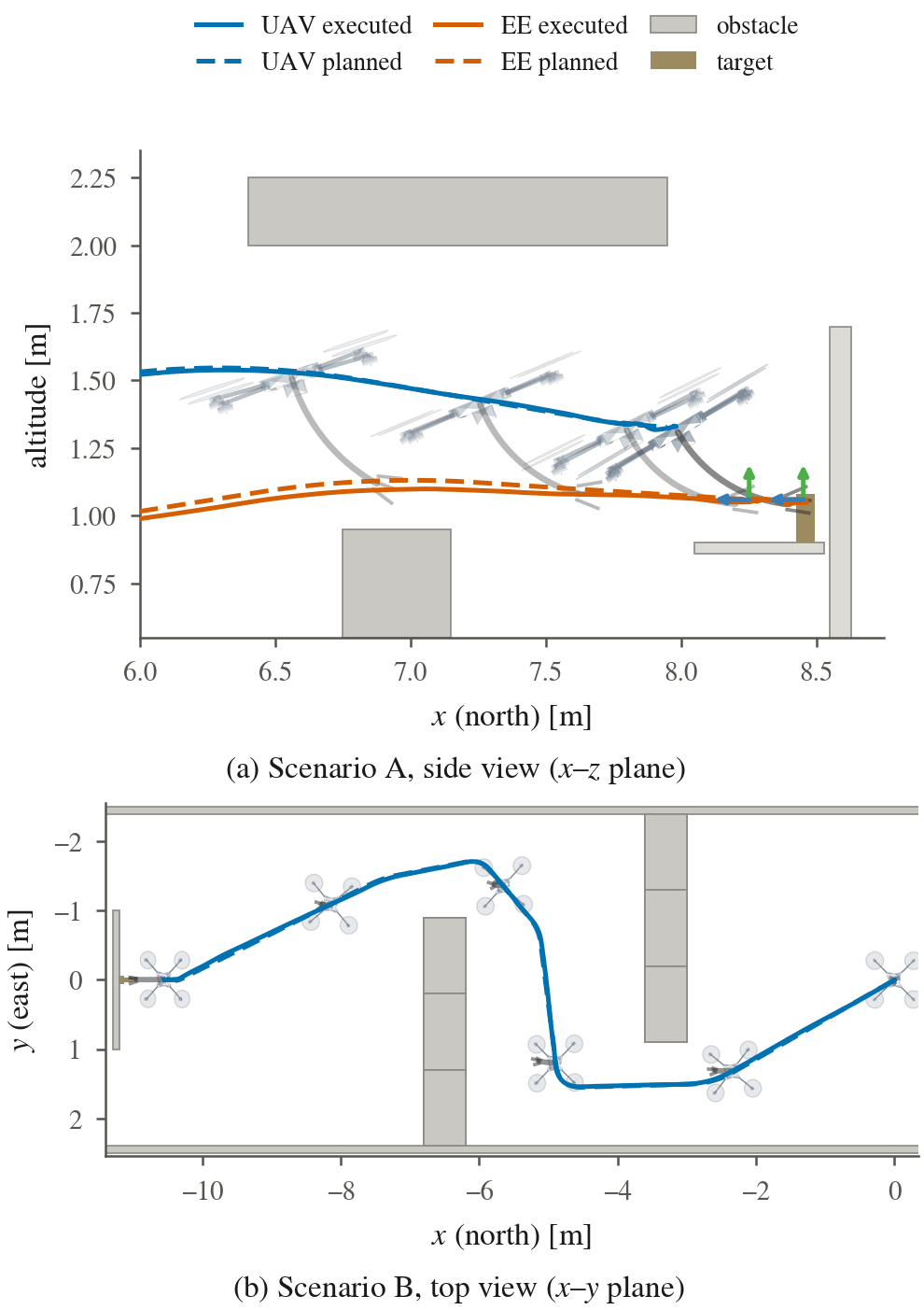}
    \caption{Executed whole-body trajectories (\acrshort{gp} runs). a) Scenario A, side view: a can in a table cusp with nearby obstacles, with the planned and measured \acrshort{uav} and \acrshort{ee} trajectories, the approach and grasp target frames, and representative whole-body configurations. b) Scenario B, top view: the \acrshort{uav} route through the obstacles to the can in the wall socket.}
    \label{fig:trajectories}
\end{figure}

Stage B produces collision-free, kinematically feasible whole-body references in both scenarios (Fig.~\ref{fig:trajectories}). In Scenario A, the UAV tilts and the arm bends to guide the gripper over a waist-high stack into the table cusp (Fig.~\ref{fig:trajectories}a); in Scenario B, the UAV follows a longer route through the slalom room (Fig.~\ref{fig:trajectories}b). The phase variable $\alpha$ coordinates motion: the UAV drives most EE movement during transit, while near the target motion is shared with arm bending. UAV position error (5.5--5.8 cm RMSE) accumulates mainly during transit. During final approach, EE weights increase tenfold and speed falls to 0.15~m/s, keeping EE error within 1.1--2.6 cm RMSE of the planned trajectory and prioritising accuracy for grasping. No run collided before grasping, but tracking error substantially reduced clearance. In Scenario A, minimum executed clearance was 1.8--4.6 cm, below the planned 6.0 cm and $d_{\mathrm{hard}}$; in Scenario B, it was 6.9--8.0 cm versus the planned 9.2 cm.

% ---------------------------------------------------------------------------- %
% ARM-MODEL CORRECTION (STAGE-C)
% ---------------------------------------------------------------------------- %

\subsection{Arm-Model Correction}

\subsubsection{Learning Systematic Error}
The \acrshort{gp} correction improves EE tracking by compensating for the systematic error arising from the gravity direction and tip mass. During flight, the error varies by less than 1~mm between runs around a mean of approximately 23~mm, while bench measurements show that it increases consistently with object mass, base tilt, and bend (Sec.~\ref{sec:soft-arm-control-with-gp-correction}). On held-out data, the \acrshort{gp} predicts $\Delta \bvec x_{\mathrm{arm}}$ with $R^2=0.95$ and $0.88$, reducing the median error of the constant-curvature prediction by more than 90\% on every split within the training envelope (Fig.~\ref{fig:gp_results}a). In closed-loop bench tests, the median error decreases by 60\% across 718 targets.

\subsubsection{GP Correction and Full Actuation}
The correction is particularly relevant when the fully actuated platform tilts to reach a target. On the bench, the \acrshort{gp} reduces this error by 64--66\% for base tilts of $30$--$54^\circ$, compared with a reduction of only 22\% for an upright base. During flight, at approximately $30^\circ$ of roll and $60^\circ$ of arm bend, the correction is less effective and reduces the error by about one-third in both scenarios, including with the $150$~g can. This limitation occurs because the \acrshort{gp} model was trained to compensate for quasi-static systematic errors, making it less effective against the highly dynamic forces experienced during flight.

\subsubsection{Accuracy, Grasp Success and Safety}
\begin{figure}[h]
    \centering
    \includegraphics[width=0.925\linewidth]{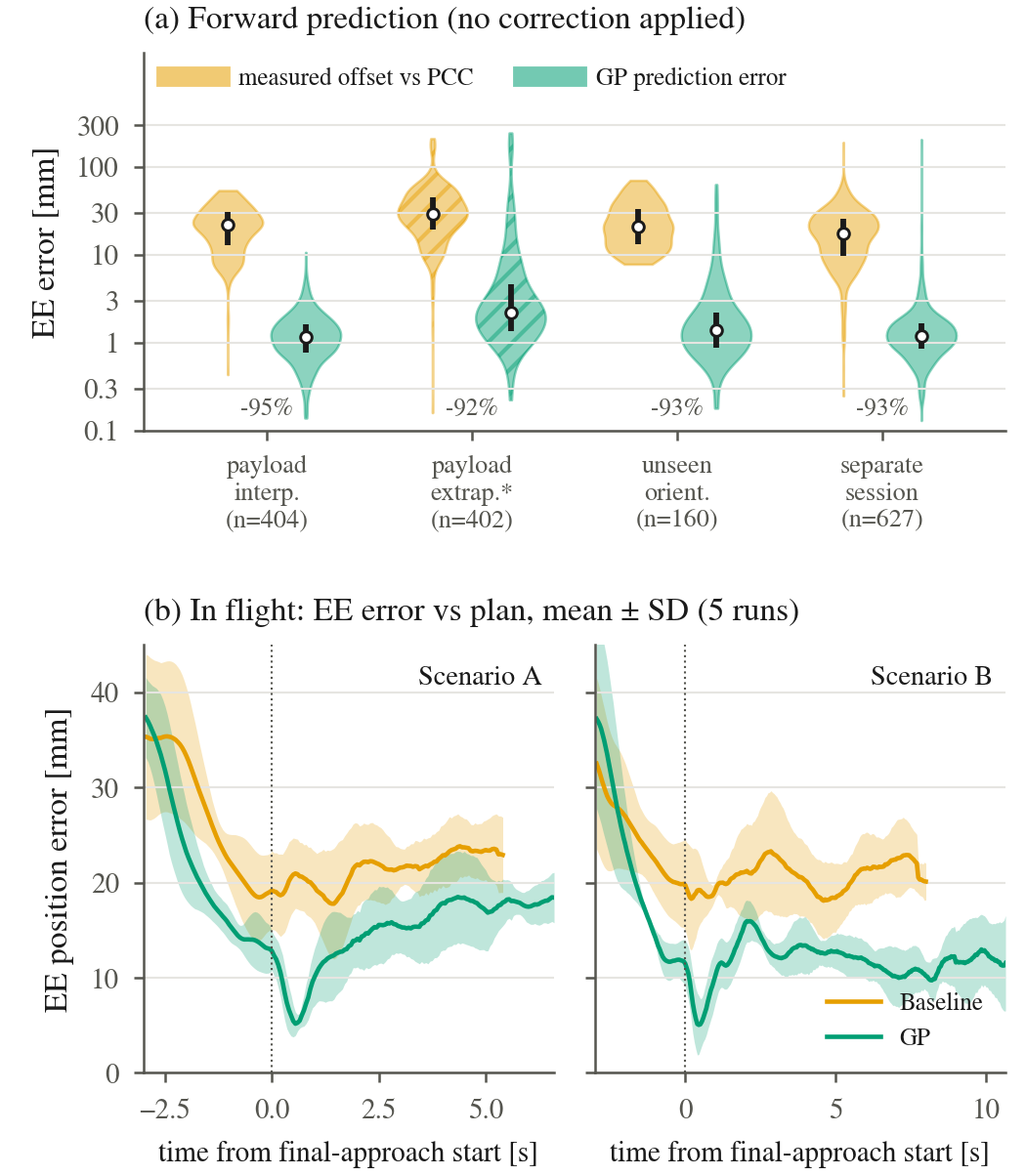}
    \caption{\acrshort{gp} correction of the soft arm. a) \acrshort{ee} error of the constant-curvature prediction before and after adding the \acrshort{gp} prediction, per held-out split (no correction applied); hatched: beyond the envelope. b) World-frame \acrshort{ee} tracking error, from 3~s before the final approach to the first finger contact, mean $\pm$ SD over 5 runs.}
    \label{fig:gp_results}
\end{figure}

The improvement in tracking and grasp success is also reflected in flight results (Fig.~\ref{fig:gp_results}b and Table~\ref{tab:table_results}). Its effect on grasp success, however, depends on how the surrounding geometry constrains the target. In Scenario A, the side grasp must keep the gripper above the shelf floor, so the target is placed 7~cm above the can centre. With the baseline controller, the systematic bias leaves the grasp centre 86--98~mm from the can at closure; with the \acrshort{gp} correction, this distance is reduced to 66--76~mm. Grasp success consequently increases from 1/5 to 4/5. The accuracy improvement also affects safety: three baseline runs hit the back wall during grasp attempts, whereas the corrected runs avoid hitting any obstacles. In Scenario B, the can axis is unconstrained, so the grasp is targeted directly on that axis. \acrshort{gp} correction significantly reduces the \acrshort{ee}'s lateral deviation from the approach axis (Table \ref{tab:table_results}), while residual errors along the approach axis are passively damped by the manipulator's inherent structural compliance, eliminating the need for an explicit impedance controller.

\begin{table}[h]
\centering
\caption{World-frame \acrshort{ee} tracking error during flight}
\label{tab:table_results}
\scriptsize
\setlength{\tabcolsep}{3pt}
\begin{tabular}{@{}lrrrrrr@{}}
\toprule
 & \multicolumn{3}{c}{Scenario A} & \multicolumn{3}{c}{Scenario B} \\
\cmidrule(lr){2-4}\cmidrule(l){5-7}
 & Base & \acrshort{gp} & $\Delta$ & Base & \acrshort{gp} & $\Delta$ \\
\midrule
\multicolumn{7}{@{}l}{\textit{\acrshort{ee} position error [mm]}} \\
\quad Hover, last 3 s & 27.8$\pm$4.2 & 21.0$\pm$7.1 & $-24$\% & 24.9$\pm$4.2 & 17.1$\pm$2.3 & $-31$\% \\
\quad Final approach & 22.9$\pm$3.4 & 16.1$\pm$2.5 & $-29$\% & 23.7$\pm$2.7 & 13.8$\pm$2.5 & $-42$\% \\
\quad At $\bvec q_{f}$, pre-contact & 24.5$\pm$5.1 & 18.4$\pm$2.3 & $-25$\% & 22.0$\pm$4.1 & 14.4$\pm$4.3 & $-35$\% \\
\quad Hold, +150 g & 29.4$^{\ast}$ & 13.7$\pm$1.9$^{\dagger}$ & $-53$\% & 30.1$\pm$1.7 & 11.3$\pm$3.0 & $-62$\% \\
\multicolumn{7}{@{}l}{\textit{Lateral deviation [mm]}} \\
\quad Final approach & 13.8$\pm$4.8 & 8.2$\pm$2.7 & $-40$\% & 18.8$\pm$2.2 & 8.5$\pm$2.1 & $-55$\% \\
\quad At $\bvec q_{f}$, pre-contact & 12.1$\pm$5.4 & 7.9$\pm$6.7 & $-35$\% & 17.6$\pm$3.7 & 7.0$\pm$3.9 & $-60$\% \\
\midrule
Grasp success & 1/5 & 4/5 &  & 5/5 & 5/5 &  \\
\bottomrule
\end{tabular}
\\[2pt]
\raggedright\scriptsize $^{\ast}$1 run, $^{\dagger}$4 runs: only runs that grasped reach the hold.
\end{table}

% ---------------------------------------------------------------------------- %
% DISCUSSION AND LIMITATIONS
% ---------------------------------------------------------------------------- %

\subsection{Limitations}
\label{sec:limitations}

Several limitations remain. First, the quasi-static \acrshort{gp} correction does not model rate-dependent deformations or structural shape—resulting in a 7–25$\%$ increase in arm error during dynamic transit. Consequently, performance is restricted to slow mission profiles and payload estimates within the training envelope ($R^2$ drops below $0.6$ at $252$~g). Second, controlling the \acrshort{uav} and arm independently ignores the highly-coupled dynamics between the two subsystems, deteriorating \acrshort{ee}'s tracking performance; the \acrshort{uav} contributes the majority of the residual world-frame \acrshort{ee} error ($26$--$35$~mm vs. $15$~mm from the arm), leaving a tight $1$~cm clearance margin in Scenario A. Finally, the planning layer relies on a kinematic \acrshort{nmpc} with fixed collision bounds ($d_{\mathrm{hard}}$) that ignore \acrshort{gp} uncertainty and residual tracking errors, while assuming a known static scene without online replanning or contact modeling.
% ---------------------------------------------------------------------------- %
% @File:         06-conclusion.tex
%
% @Brief:        Main findings and future directions
%
% @Date:         28/09/2026
% ---------------------------------------------------------------------------- %

\section{Conclusion}
\label{sec:conclusion}

This work presented a hierarchical planning and control approach for soft aerial grasping using a fully actuated UAV carrying a continuum arm with a gripper. The framework integrates constrained inverse kinematics for selecting terminal configurations, RRT* for global collision-free whole-body path planning, and real-time NMPC for generating local trajectories of the coupled system. Additionally, a GP-based correction was incorporated to compensate for discrepancies between the end-effector position and constant-curvature forward kinematics used during planning. Software-in-the-loop experiments across two scenarios demonstrated the framework's performance. During flight, the GP correction reduced arm-model error by approximately one-third and increased grasp success from 1/5 to 4/5 trials in the accuracy-limited scenario. Nevertheless, rate-dependent arm deformation and UAV tracking errors remained important limitations, potentially reducing effective collision-clearance margins and grasp accuracy. Future research will address physical platform validation, GP correction for dynamic arm behaviour, and integration of tracking uncertainty into collision-clearance planning.

% Add citations and entries to references.bib, then enable BibTeX below.
% Install tabIEEEtran.bst or use the bibliography style required by the journal.
% Alternatively, use a thebibliography environment as in ieeeconf/root.tex.
\bibliographystyle{IEEEtran}
\bibliography{references}

\end{document}